%% file: main.tex
\documentclass{article}

\makeatletter
\def\input@path{{./}}
\makeatother
\PassOptionsToPackage{sort}{natbib}
\usepackage[preprint]{colm2026_conference}
\usepackage{fontspec}

\normalfont
\usepackage{microtype}
\usepackage{graphicx}
\usepackage{trimclip}
\usepackage{xcolor}
\usepackage{booktabs}
\usepackage{array}
\usepackage{amsmath,amssymb}
\usepackage{multirow}
\usepackage{enumitem}
\definecolor{oursblue}{HTML}{EEF4FA}
\usepackage{colortbl}
\usepackage{float}
\usepackage{wrapfig}
\usepackage{subcaption}
\usepackage{tikz}
\usepackage{tcolorbox}
\usepackage{pgfplots}
\pgfplotsset{compat=1.18}
\usepgfplotslibrary{groupplots}
\usepackage{hyperref}
\usepackage{url}
\usepackage{fontawesome5}
\newcommand{\emailicon}{\textsuperscript{\faEnvelope[regular]}}

\definecolor{abyss}{HTML}{121D36}
\definecolor{polarnight}{HTML}{1A2947}
\definecolor{nebula}{HTML}{2B3F66}
\definecolor{steeltrail}{HTML}{6D87BD}
\definecolor{skytrail}{HTML}{8FA8D8}
\definecolor{starlight}{HTML}{DFE7F5}
\definecolor{warmstar}{HTML}{E8D9C4}
\definecolor{allsparkwordmark}{HTML}{16233F}
\definecolor{allsparkspark}{HTML}{4A659C}
\definecolor{electricblue}{HTML}{3866FF}
\definecolor{covercream}{HTML}{EEF3FA}
\definecolor{coveraccent}{HTML}{3866FF}
\colorlet{pevekpurple}{skytrail}
\colorlet{bargray}{steeltrail}
\colorlet{barlgray}{starlight}

\newfontfamily\outfit[
  Path=assets/fonts/,
  UprightFont=Outfit-Regular.ttf,
  BoldFont=Outfit-SemiBold.ttf
]{Outfit}

\setlist[itemize]{leftmargin=*,topsep=2pt,itemsep=1pt}
\setlist[enumerate]{leftmargin=*,topsep=2pt,itemsep=1pt}

\hypersetup{
  colorlinks=true,
  linkcolor=electricblue,
  citecolor=electricblue,
  urlcolor=coveraccent,
  filecolor=electricblue
}
\setcitestyle{numbers,open={},close={},comma}

\newcommand{\reportshort}{Learning to See from Chains of Thought}
\newcommand{\reportsubtitle}{Selective Visual Updates for Multimodal Continual Pre-training}
\newcommand{\reporttitle}{\reportshort: \reportsubtitle}
\title{\reporttitle}
\author{AllSpark Team}

\begin{document}
\raggedbottom

\fancyhead{}
\renewcommand{\headrulewidth}{0pt}
\color{abyss}
\thispagestyle{empty}

\vspace*{-0.44in}
\begin{tcolorbox}[
  width=\linewidth,
  colback=covercream,
  colframe=covercream,
  boxrule=0pt,
  arc=14pt,
  outer arc=14pt,
  boxsep=0pt,
  left=20pt,
  right=20pt,
  top=13pt,
  bottom=11pt
]
  {\outfit\fontsize{21.5}{25.5}\selectfont\bfseries\centering
    \textcolor{coveraccent}{\reportshort}:\hspace{0.25em}\reportsubtitle\par}
  \vspace{1.45em}
  {\bfseries\centering AllSpark Team\par}

  \vspace{0.75em}
  \begingroup
  \normalfont
  \setlength{\parindent}{0pt}
  \setlength{\parskip}{0pt}
  \input{abstract}
  \par
  \endgroup

  \vspace{0.65em}
  \noindent
  \begin{minipage}[b]{0.72\linewidth}
    \outfit\fontsize{8.4}{10.2}\selectfont
    \textbf{Date:} \today
    \hfill
    \href{https://github.com/AllSpark-Research/VS-CPT}{%
      \faGithub\enspace github.com/AllSpark-Research/VS-CPT}
  \end{minipage}%
  \hfill
  \begin{minipage}[b]{0.25\linewidth}
    \raggedleft
    \raisebox{-0.30em}{\includegraphics[height=16pt]{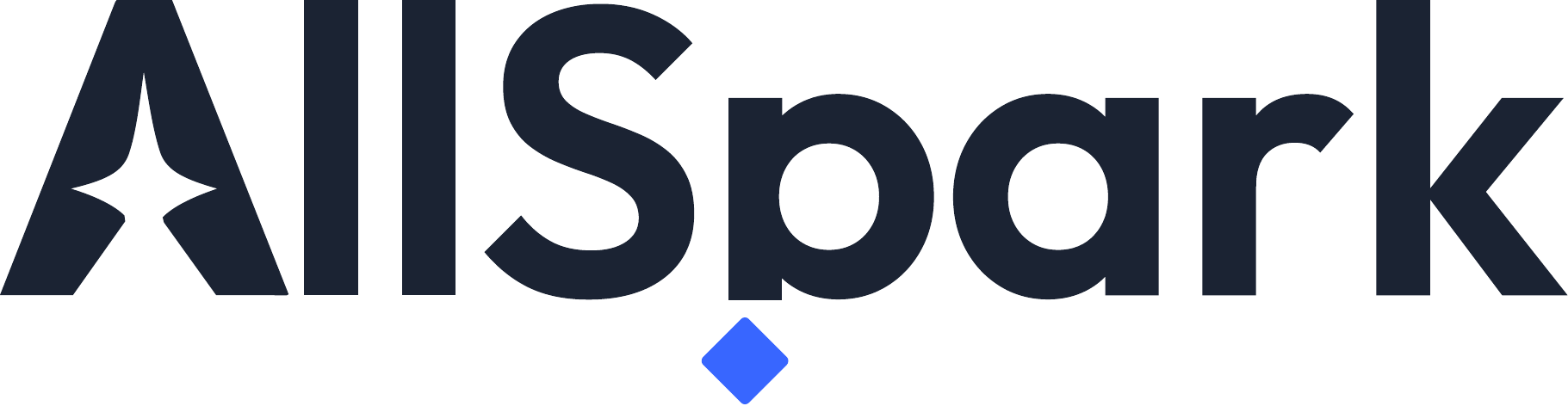}}%
  \end{minipage}
\end{tcolorbox}

\vspace{0.1em}
\input{report-body}

\end{document}

%% file: abstract.tex
Continual pre-training (CPT) on long chain-of-thought (CoT) trajectories offers a promising route toward stronger reasoning base models, yet extending this paradigm to multimodal models raises an unresolved question: How should the vision encoder and modality aligner be updated during multimodal CPT? 
We observe that multimodal CoT trajectories are commonly dominated by text-only reasoning, with relatively few tokens devoted to visual observations. 
Gradients from text-only reasoning steps may interfere with visual learning when all tokens contribute equally to vision encoder updates. 
To address this issue, we introduce \textbf{VS-CPT}, a coarse-to-fine selective visual update framework for large-scale multimodal CPT. Specifically, VS-CPT first uses a lightweight classifier to isolate visual-reading spans, then scores fine-grained visual sensitivity within them via the Jensen-Shannon divergence between original and corrupted-image predictive distributions. These scores are mapped into token-level weights that selectively guide ViT and Aligner updates while the LLM learns the full chain. On Qwen3.5-9B-Base and Qwen3.5-35B-A3B-Base, VS-CPT assigns nonzero visual weights to approximately 12\% of answer tokens. Across eight multimodal benchmarks, it achieves mean accuracies of 74.24\% and 76.57\%, outperforming full-chain CPT by 2.69 and 1.77 percentage points, respectively.

%% file: report-body.tex
\begin{figure}[H]
  \centering
  \includegraphics[width=\textwidth]{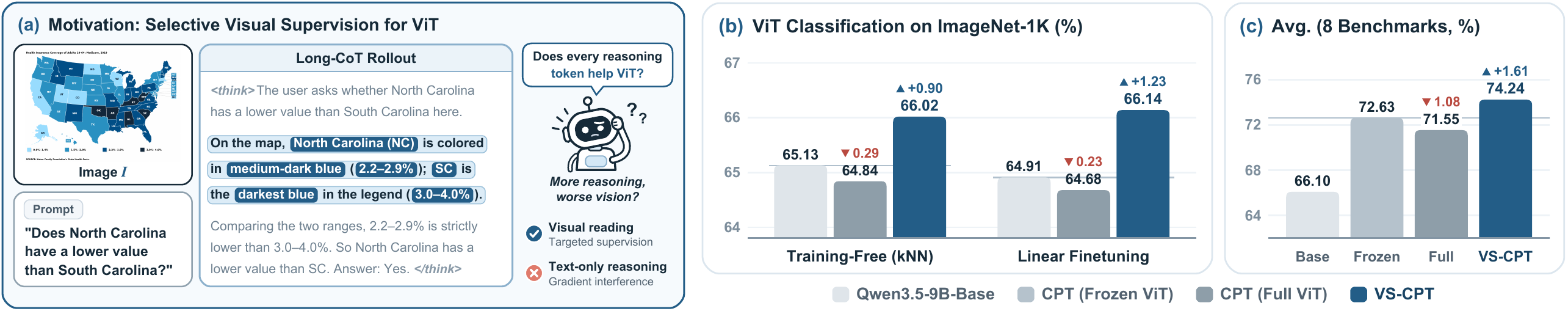}
  \caption{(a) Visual observations and text-only reasoning steps may contribute differently to ViT learning. On Qwen3.5-9B-Base, full-chain CPT yields (b) lower ImageNet-1K probe accuracy than the pre-CPT ViT and (c) lower mean accuracy across eight multimodal benchmarks than CPT with a frozen visual branch. \textbf{VS-CPT} improves both metrics over their respective baselines.}
  \label{fig:teaser}
\end{figure}

\section{Introduction}
\label{sec:intro}

Continual pre-training (CPT) on large-scale long chain-of-thought (Long CoT) data has emerged as a key stage for building large language models (LLMs) with strong reasoning capabilities \citep{deepseekai2025deepseekr1,wang2025octothinker}. Through teacher-forced next-token prediction, models systematically acquire behaviors such as problem decomposition, multi-step deduction, and self-reflection. This substantially strengthens long-horizon problem solving and provides a higher-quality initialization for subsequent instruction tuning and reinforcement learning.

This paradigm is also extending to native multimodal large language models (MLLMs). To jointly achieve fine-grained visual perception and complex cross-modal reasoning, multimodal CPT usually incorporates large-scale image-text Long CoT data within a unified architecture consisting of a vision encoder (ViT) \citep{dosovitskiy2021vit}, a modality aligner (Aligner), and an LLM backbone \citep{wang2024qwen2vl,chen2024internvl25,kimiteam2025kimivl}. During this stage, the ViT and Aligner are typically unfrozen and jointly updated to adapt visual representations to new domains \citep{chen2024sharegpt4v,li2025llavaonevision,chen2024internvl25}.

In a multimodal Long CoT trajectory, many reasoning steps draw on information already stated in the text. Under full-chain supervision, these steps contribute gradients to the ViT alongside tokens that describe visual evidence. We hypothesize that gradients from text-only reasoning steps may interfere with visual learning. In our experiments, the ViT achieves lower ImageNet-1K~\citep{deng2009imagenet} classification accuracy after full-chain CPT than before CPT (Figure~\ref{fig:teaser}b).

To address this issue, we propose \textbf{VS-CPT}, a \textbf{V}isual \textbf{S}elective gradient weighting framework for multimodal \textbf{CPT}. Accurately identifying visual perception tokens across tens of billions of continual pre-training tokens poses a dual challenge of efficiency and precision. To overcome this bottleneck, VS-CPT employs a coarse-to-fine two-stage mechanism to localize visual perception tokens effectively. In the offline stage, we train VS-Jev-2B, a lightweight token-level decision model, to semantically identify coarse-grained candidate perception tokens. During online training, these candidate tokens are further scored by replacing the input image with a noise image and computing the Jensen-Shannon (JS) divergence between the original and noisy predictive distributions. These scores are then mapped into token-level weights that selectively modulate the gradient updates of the ViT and Aligner, while the LLM continues to learn from the full reasoning chain. Across eight multimodal benchmarks on Qwen3.5-9B-Base and Qwen3.5-35B-A3B-Base~\citep{team2026qwen3}, VS-CPT assigns nonzero visual weights to approximately 12\% of answer tokens and outperforms full-chain CPT by 2.69 and 1.77 percentage points in mean accuracy, respectively. Both models retain an advantage in mean accuracy after reinforcement learning. On ImageNet-1K, VS-CPT also yields higher kNN and linear probe accuracies than both full-chain CPT and the pre-CPT base model.

Overall, our main contributions are summarized as follows.
\begin{itemize}[leftmargin=*]
    \item We find that full-chain CPT yields lower ImageNet-1K probe accuracy than the pre-CPT ViT and lower mean multimodal perception accuracy than CPT with a frozen visual branch on both models.
    \item We propose VS-CPT, a scalable coarse-to-fine selective visual gradient weighting framework that combines an offline lightweight decision model (VS-Jev-2B) with online distributional JS divergence to selectively update the ViT and Aligner while preserving full-chain learning for the LLM.
    \item On both models, VS-CPT achieves higher mean accuracy across eight multimodal benchmarks than either baseline and improves ImageNet-1K probe accuracy. On Qwen3.5-9B-Base, VS-CPT increases training time per step by 19.8\% relative to full-chain CPT (Appendix~\ref{app:efficiency}).
\end{itemize}

\section{Related Work}
\label{sec:related_work}

\paragraph{Multimodal Continual Pre-Training.}
Continual pre-training (CPT), or mid-training, bridges general pre-training and post-training by instilling structured reasoning before reinforcement learning \citep{wang2025octothinker}. Recent multimodal pipelines extend this stage with diverse visual domains and long reasoning corpora \citep{chen2024sharegpt4v,li2025llavaonevision,wang2024qwen2vl,chen2024internvl25,kimiteam2025kimivl}, increasingly unfreezing the ViT to adapt visual features to charts, documents, and dense OCR \citep{chen2024sharegpt4v,chen2024internvl25,tong2024cambrian}. With uniform next-token supervision, even reasoning steps that rely primarily on textual context can influence ViT updates.

\paragraph{Selective Token-Level Supervision.}
In language modeling, selective token-level training shows that uniform cross-entropy wastes capacity on redundant or noisy tokens \citep{lin2024rho1}. In multimodal models, related works introduce auxiliary perception tokens for intermediate visual reasoning \citep{bigverdi2025aurora}, contrast original and distorted images at decoding time to mitigate hallucinations \citep{leng2024vcd}, or weight perceptually pivotal tokens during reinforcement learning \citep{huang2025vppo,zhang2026tpae}.
Contrastive Alignment (CAL)~\citep{xiao2024seeing} reweights the image-text alignment loss based on how much each target token's logit changes when the image is removed.
During Long CoT CPT, VS-CPT combines offline visual-reading masks with online full-vocabulary JS divergence between predictions for original and corrupted images, applying the resulting weights only to ViT and Aligner updates while the LLM learns uniformly from the full chain.

\section{Method}
\label{sec:method}

\begin{figure*}[t]
  \centering
  \includegraphics[width=\textwidth]{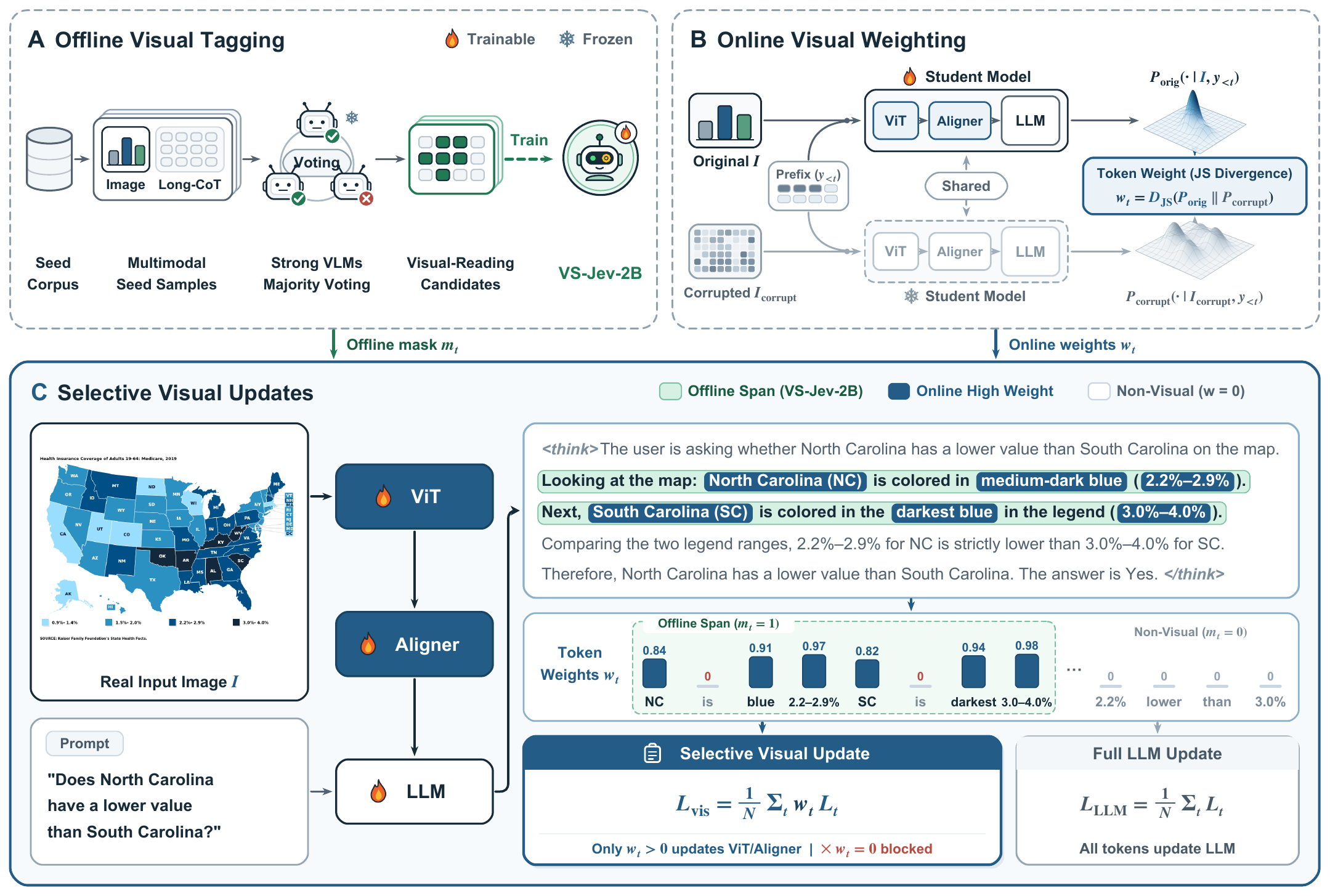}
  \caption{Overview of \textbf{VS-CPT}. (A) \textbf{Offline Visual Tagging}: consensus voting across strong frozen VLMs yields token-level visual-reading candidates to train a lightweight classifier (VS-Jev-2B). (B) \textbf{Online Visual Weighting}: teacher-forced dual forward passes on the original image $I$ and corrupted image $I_{\mathrm{corrupt}}$ compute token-level JS divergence weights $w_t$. (C) \textbf{Selective Visual Updates}: all tokens update the LLM uniformly ($w=1$), whereas only visual-reading tokens with $w_t > 0$ propagate gradients to the ViT and Aligner.}
  \label{fig:method}
\end{figure*}

A common approach to identifying visual perception tokens is to perturb the input image and measure the resulting shift in predictive distributions \citep{leng2024vcd,huang2025vppo}. However, image perturbation can also shift predictions for non-visual tokens that organize the discourse (see Section~\ref{sec:visualization}). Another intuitive approach is to train a lightweight token-level scorer. Yet we find that fine-grained perception tokens are highly sparse and scattered across long trajectories. In our validation experiments, the scorer achieves higher F1 on coarse visual-reading spans than on fine-grained perturbation labels (see Appendix~\ref{app:jev_analysis}).

To combine their complementary strengths, \textbf{VS-CPT} adopts a coarse-to-fine two-stage framework. The offline semantic classification bounds where visual reading occurs, while online image perturbation scores which specific tokens depend on visual input for the current student. Below, we first formalize the decoupled optimization objective and then detail the two-stage weight construction.

\subsection{Preliminaries}
We conduct multimodal continual pre-training on our in-house multimodal Long CoT corpus $\mathcal{D}$, which comprises approximately 5.25M image-text reasoning trajectories (18.25B multimodal tokens) generated by strong teacher MLLMs across diverse perception and reasoning domains, including charts, documents, OCR, and visual mathematics. Each training sample is denoted as $(I, Q, Y)$, where $I$ is the input image, $Q$ is the textual prompt, and $Y = (y_1, \dots, y_N)$ is the teacher-generated reasoning trajectory.

A native MLLM consists of a vision encoder $\theta_v$ (ViT), a modality aligner $\theta_a$ (Aligner), and a language backbone $\theta_l$ (LLM). The input image $I$ is encoded into visual tokens $Z = f_{\theta_a}(f_{\theta_v}(I))$, which are concatenated with $Q$ and $Y$ for autoregressive modeling. Under teacher-forced next-token prediction, the cross-entropy loss at answer token $y_t$ is defined as
\begin{equation}
\ell_t = -\log p_\theta(y_t \mid I, Q, y_{<t}).
\end{equation}
Let $S$ denote the set of all valid supervised answer tokens across the global batch (excluding prompts, image placeholders, padding, and masked positions), with $N = |S|$. Standard multimodal CPT optimizes all parameters $(\theta_v, \theta_a, \theta_l)$ jointly using the uniform average $\frac{1}{N} \sum_{t \in S} \ell_t$. Under this objective, even tokens whose predictions depend little on the image can contribute gradients to $\theta_v$ and $\theta_a$.

\subsection{Offline Coarse-Grained Visual Tagging}
\label{sec:offline_tagging}

\paragraph{Visual Annotations.}
We first construct a reference annotation set $\mathcal{D}_{\mathrm{ann}} \subset \mathcal{D}$ across diverse data sources, task domains, and response lengths. For each sample $(I, Q, Y) \in \mathcal{D}_{\mathrm{ann}}$, we employ three strong multimodal LLMs with thinking mode enabled, namely Qwen3.8-flash-next, Kimi K3, and GPT-6-Sol, to independently assign binary token-level labels (visual or non-visual) conditioned on $(I, Q, Y)$. Tokens are labeled as visual only when they directly read or describe concrete visual evidence, such as objects, text, numerical values, colors, positions, or spatial relations, whether during initial observation or backtracking verification, whereas pure calculation, formula manipulation, language organization, and question restatement are labeled as non-visual. The final consensus label for each token is determined by majority voting across the three models. We manually checked the consensus labels on randomly sampled trajectories (see Appendix~\ref{app:jev_analysis}).

\paragraph{VS-Jev-2B.}
Using the consensus-annotated set $\mathcal{D}_{\mathrm{ann}}$, we train VS-Jev-2B, a lightweight token-level decision model built on a Qwen3.5-2B backbone. Given $(I, Q, Y)$, the model directly outputs the probability $\hat{m}_t = p_{\mathrm{Jev}}(y_t \mid I, Q, Y) \in [0, 1]$ that a queried token $y_t$ belongs to a visual-reading region without generating additional reasoning text. Let $c_t \in \{0, 1\}$ denote the consensus label of $y_t$ and $\tilde{c}_t = (1 - \epsilon)c_t + \epsilon(1 - c_t)$ be the label-smoothed target with smoothing factor $\epsilon$. Over a set of sampled token positions $\Omega$, VS-Jev-2B is optimized with label-smoothed binary cross-entropy:
\begin{equation}
\mathcal{L}_{\mathrm{Jev}} = -\frac{1}{|\Omega|} \sum_{t \in \Omega} \bigl[\tilde{c}_t \log \hat{m}_t + (1 - \tilde{c}_t) \log(1 - \hat{m}_t)\bigr].
\end{equation}

\paragraph{Offline Corpus Tagging.}
Once trained, VS-Jev-2B is frozen and run once offline across the full corpus $\mathcal{D}$ using shared-prefix caching and batched decision queries for efficient token-wise scoring. Predictions are aligned to the tokenizer of each target student model via character-span mapping and binarized with a threshold $\tau_{\mathrm{Jev}}$ to produce the token-level visual mask $\mathbf{m} = (m_1, \dots, m_N)$ stored alongside each sample $(I, Q, Y) \in \mathcal{D}$,
\begin{equation}
m_t = \mathbf{1}\bigl[p_{\mathrm{Jev}}(y_t) \ge \tau_{\mathrm{Jev}}\bigr].
\end{equation}
In this way, VS-Jev-2B establishes an efficient semantic boundary that filters out extended pure-text derivations and non-visual discourse openings ahead of training, leaving model-dependent fine-grained weighting to the online stage.

\subsection{Online Fine-Grained Visual Weighting}
\label{sec:online_weighting}

\paragraph{Visual Perturbation.}
At each CPT step, the current student model $p_\theta$ executes two teacher-forced forward passes over the same prompt $Q$ and teacher trajectory $Y$. The original-image pass processes $(I, Q, Y)$ to produce the next-token predictive distribution,
\begin{equation}
P_t = p_\theta(\cdot \mid I, Q, y_{<t}).
\end{equation}
Meanwhile, the paired pass replaces $I$ with a corrupted image $I_{\mathrm{corrupt}}$ (Gaussian noise) while keeping $Q$ and the exact preceding prefix $y_{<t}$ unchanged, yielding the control distribution,
\begin{equation}
\widetilde{P}_t = p_\theta(\cdot \mid I_{\mathrm{corrupt}}, Q, y_{<t}).
\end{equation}
To avoid sequence-length or positional-encoding shifts confounding the comparison, $I_{\mathrm{corrupt}}$ matches the resolution, preprocessing, and visual token layout of $I$. Computing both distributions with the live student ensures that visual sensitivity adapts dynamically as the model's visual competence evolves during training.
\paragraph{Distributional Weighting.}
For each answer token $y_t$, we quantify its fine-grained visual dependency via the Jensen-Shannon (JS) divergence between the two full-vocabulary predictive distributions. Letting $M_t = (P_t + \widetilde{P}_t)/2$, we compute
\begin{equation}
d_t = \frac{1}{2} D_{\mathrm{KL}}(P_t \,\|\, M_t) + \frac{1}{2} D_{\mathrm{KL}}(\widetilde{P}_t \,\|\, M_t).
\end{equation}
A large $d_t$ indicates that the prediction is sensitive to image corruption. This sensitivity can reflect visual evidence or a change in the model's preferred phrasing. Tokens that repeat facts already stated in $y_{<t}$ may have small $d_t$ even when those facts originally came from the image. To suppress small fluctuations, we first apply a dead-zone threshold,
\begin{equation}
    x_t = \max(d_t - \tau_0, 0)
\end{equation}
where $\tau_0 > 0$ serves as a noise floor that zeros out minor background perturbations. We then apply smooth concave saturation to prevent high-confidence closed-set visual tokens (such as simple digits or basic colors) from overwhelming open-ended visual concepts,
\begin{equation}
s_t = \tanh\!\left(\frac{x_t}{T}\right),\end{equation}
where $T > 0$ controls the saturation slope and bounds $s_t \in [0, 1]$.

\subsection{Selective Visual Updates}
\label{sec:selective_updates}

To combine the semantic constraint from offline visual tagging (Section~\ref{sec:offline_tagging}) with the model-aware online visual sensitivity (Section~\ref{sec:online_weighting}), we take their intersection to form the final token-level visual weight,
\begin{equation}
w_t = m_t \cdot s_t.
\end{equation}

During backpropagation, we detach $w_t$ from the computation graph so that it acts strictly as a constant supervision weight rather than an optimization target. Consequently, only tokens that both fall within a visual-reading region ($m_t = 1$) and exhibit above-threshold visual sensitivity ($s_t > 0$) receive nonzero visual supervision.

Given the batch token set $S$ with $N = |S|$, VS-CPT defines two decoupled training objectives sharing the same averaging denominator $N$,
\begin{equation}
\mathcal{L}_{\mathrm{LLM}} = \frac{1}{N} \sum_{t \in S} \ell_t, \quad
\mathcal{L}_{\mathrm{vis}} = \frac{1}{N} \sum_{t \in S} w_t \ell_t.
\end{equation}
Gradients from these two objectives are routed to distinct parameter groups rather than backpropagated from a single summed loss,
\begin{equation}
\begin{aligned}
g_{\theta_l} &= \nabla_{\theta_l} \mathcal{L}_{\mathrm{LLM}}, \\
g_{\theta_v} &= \nabla_{\theta_v} \mathcal{L}_{\mathrm{vis}}, \quad
g_{\theta_a} = \nabla_{\theta_a} \mathcal{L}_{\mathrm{vis}}.
\end{aligned}
\end{equation}
In this way, every valid answer token contributes uniformly to updating the LLM backbone $\theta_l$, whereas only selected perception tokens drive updates to the ViT $\theta_v$ and Aligner $\theta_a$.

\section{Experiments}
\label{sec:experiments}
\subsection{Experimental Setup}
\label{sec:exp_setup}
\paragraph{Models and Data.}
We conduct our primary continual pre-training experiments on Qwen3.5-9B-Base and Qwen3.5-35B-A3B-Base~\citep{team2026qwen3} using our in-house multimodal Long CoT corpus $\mathcal{D}$, which contains 5.25M trajectories spanning 186 source datasets and an estimated 12.47B answer tokens, as detailed in Appendix~\ref{app:training_data}. All methods are trained on the identical data mixture and sequence order to ensure fair comparison.

\begin{table}[t]
\centering
\footnotesize
\setlength{\tabcolsep}{3pt}
\begin{tabular}{lcccccccccc}
\toprule
\multirow{2}{*}{\textbf{Method}} & \multirow{2}{*}{\textbf{ViT Tok.}} & \multicolumn{4}{c}{\textbf{Multimodal Perception}} & \multicolumn{4}{c}{\textbf{Multimodal Reasoning}} & \multirow{2}{*}{\textbf{Overall}} \\
\cmidrule(lr){3-6} \cmidrule(lr){7-10}
 & & CountQA & OCRB & VStar & RWQA & MathV & MMMU-P & OCR-R & ChartM & \\
\midrule
\multicolumn{11}{l}{\textit{Qwen3.5-9B-Base}} \\
\midrule
Base & -- & 35.41 & 90.70 & 85.86 & 76.99 & 64.47 & 62.20 & 61.65 & 51.50 & 66.10 \\
Freeze ViT & 0.00\% & 47.12 & 90.23 & 85.18 & \textbf{79.73} & 75.38 & 65.93 & 67.56 & 69.88 & 72.63 \\
Full-Chain CPT & 100.00\% & 45.09 & 89.12 & 83.75 & 75.90 & 76.13 & 64.19 & 68.80 & 69.41 & 71.55 \\
VS-CPT (Coarse-Only) & 32.81\% & 48.12 & 91.34 & 86.23 & 78.99 & 75.77 & \textbf{66.31} & 68.51 & 71.35 & 73.33 \\
VS-CPT (Fine-Only) & 24.28\% & 48.74 & 91.26 & 85.95 & 79.08 & 76.60 & 65.80 & 69.38 & 70.82 & 73.45 \\
\rowcolor{oursblue} \textbf{VS-CPT} & \textbf{12.81\%} & \textbf{49.23} & \textbf{91.57} & \textbf{87.48} & 78.92 & \textbf{77.71} & 66.02 & \textbf{70.06} & \textbf{72.95} & \textbf{74.24} \\
\midrule
\multicolumn{11}{l}{\textit{Qwen3.5-35B-A3B-Base}} \\
\midrule
Base & -- & 43.72 & 91.70 & 87.96 & 77.12 & 69.44 & 67.34 & 63.89 & 58.50 & 69.96 \\
Freeze ViT & 0.00\% & 49.82 & 90.67 & 87.43 & 83.47 & 78.98 & 75.22 & 70.01 & 69.95 & 75.69 \\
Full-Chain CPT & 100.00\% & 49.05 & 91.44 & 84.24 & 83.47 & 77.27 & 73.69 & 69.77 & 69.44 & 74.80 \\
VS-CPT (Coarse-Only) & 32.81\% & 50.33 & 91.05 & 85.42 & 84.10 & 78.56 & 74.31 & 69.62 & 69.49 & 75.36 \\
VS-CPT (Fine-Only) & 20.39\% & 50.98 & 91.28 & 87.34 & \textbf{84.97} & 79.43 & 75.09 & 69.73 & 69.54 & 76.05 \\
\rowcolor{oursblue} \textbf{VS-CPT} & \textbf{11.03\%} & \textbf{51.16} & \textbf{92.29} & \textbf{88.31} & 84.74 & \textbf{79.56} & \textbf{75.47} & \textbf{70.55} & \textbf{70.45} & \textbf{76.57} \\
\bottomrule
\end{tabular}
\caption{Main CPT results on Qwen3.5-9B-Base and Qwen3.5-35B-A3B-Base across multimodal perception and reasoning benchmarks (pass@1 accuracy). ViT Tok. denotes the percentage of answer tokens contributing nonzero gradients to the ViT and Aligner. OCRB, VStar, RWQA, MathV, MMMU-P, OCR-R, and ChartM denote OCRBench~\citep{liu2024ocrbench}, VStarBench~\citep{wu2024vstar}, RealWorldQA~\citep{xai2024realworldqa}, MathVision~\citep{wang2024mathvision}, MMMU-Pro~\citep{yue2024mmmupro}, OCR-Reasoning~\citep{huang2025ocrreasoning}, and ChartMuseum~\citep{tang2025chartmuseum}, respectively.}
\label{tab:main_results}
\end{table}

\paragraph{Baselines.}
We compare VS-CPT against the pre-CPT checkpoint, standard multimodal CPT paradigms, and two single-stage variants of our framework:
\begin{itemize}[leftmargin=*]
\item \textbf{Base} denotes the original pre-CPT checkpoint prior to continual pre-training.
\item \textbf{Freeze ViT} freezes both the ViT and Aligner while updating only the LLM across all valid tokens (0\% visual update tokens).
\item \textbf{Full-Chain CPT} unfreezes the ViT and Aligner and applies uniform supervision across every valid token in the Long CoT trajectory (100\% visual update tokens).
\item \textbf{VS-CPT (Coarse-Only)} sets $s_t \equiv 1$, relying solely on offline VS-Jev-2B masks.
\item \textbf{VS-CPT (Fine-Only)} sets $m_t \equiv 1$, relying solely on online JS divergence weighting.
\end{itemize}

\paragraph{Evaluation Benchmarks.}
We evaluate all models across eight multimodal benchmarks spanning two categories, including CountQA~\citep{tamarapalli2025countqa}, OCRBench~\citep{liu2024ocrbench}, VStarBench~\citep{wu2024vstar}, and RealWorldQA~\citep{xai2024realworldqa} for multimodal perception, as well as MathVision~\citep{wang2024mathvision}, MMMU-Pro~\citep{yue2024mmmupro}, OCR-Reasoning~\citep{huang2025ocrreasoning}, and ChartMuseum~\citep{tang2025chartmuseum} for multimodal reasoning. Across all benchmarks, we report pass@1 accuracy under a fixed context length of 96K tokens. We use Qwen3.8-27B~\citep{qiu2026qwen38} as the judge model for answer verification across all benchmarks.

\paragraph{Implementation Details.}
For offline tagging, VS-Jev-2B is initialized from the pretrained UniJev/CORA-2B checkpoint (Qwen3.5-2B backbone) and trained on a group-disjoint split of $\mathcal{D}_{\mathrm{ann}}$ comprising 3,775 training and 366 validation samples. We optimize its decision head, language-backbone LoRA adapters~\citep{hu2022lora}, and visual merger using label-smoothed binary cross-entropy ($\epsilon = 0.1$) and apply a threshold of $\tau_{\mathrm{Jev}} = 0.5$ during offline corpus tagging. On the validation split, the resulting VS-Jev-2B tagger achieves 95.34\% accuracy and 89.19\% F1 on coarse visual-reading identification. For online weighting, we set $\tau_0 = 10^{-3}$ and divide $x_t$ by the saturation temperature $T$ before applying $\tanh$. The default is $T = 10^{-2}$ for both models.
During CPT, we perform full-parameter training for 1 epoch using sequence packing with a global batch size of 256 packed sequences and a maximum sequence length of 65,536 tokens. Models are optimized with Adam~\citep{kingma2015adam} using $(\beta_1, \beta_2) = (0.9, 0.95)$, a weight decay of 0.1, and gradient-norm clipping at 1.0. The LLM learning rate increases linearly to $10^{-5}$ over the first 5\% of steps, then follows a cosine decay to $10^{-6}$.
The ViT and Aligner share a learning rate of $2 \times 10^{-6}$ for 9B and $1 \times 10^{-6}$ for 35B-A3B.

\begin{table}[t]
\centering
\footnotesize
\setlength{\tabcolsep}{4pt}
\begin{tabular}{lccccccccc}
\toprule
\multirow{2}{*}{\textbf{CPT Initialization}} & \multicolumn{4}{c}{\textbf{Multimodal Perception}} & \multicolumn{4}{c}{\textbf{Multimodal Reasoning}} & \multirow{2}{*}{\textbf{Overall}} \\
\cmidrule(lr){2-5} \cmidrule(lr){6-9}
 & CountQA & OCRB & VStar & RWQA & MathV & MMMU-P & OCR-R & ChartM & \\
\midrule
\multicolumn{10}{l}{\textit{Qwen3.5-9B-Base + RL}} \\
\midrule
Freeze ViT & 49.03 & 89.75 & 87.23 & 80.45 & 78.16 & 66.32 & 70.34 & 73.21 & 74.31 \\
Full-Chain CPT & 48.45 & 89.84 & 86.12 & 80.30 & 79.05 & 66.32 & 70.12 & 71.73 & 73.99 \\
\rowcolor{oursblue} \textbf{VS-CPT} & \textbf{51.23} & \textbf{91.98} & \textbf{89.97} & \textbf{80.65} & \textbf{80.21} & \textbf{69.74} & \textbf{71.54} & \textbf{76.43} & \textbf{76.47} \\
\midrule
\multicolumn{10}{l}{\textit{Qwen3.5-35B-A3B-Base + RL}} \\
\midrule
Freeze ViT & 50.85 & 92.54 & 89.32 & 84.65 & 82.74 & 74.98 & 71.56 & 72.98 & 77.45 \\
Full-Chain CPT & 50.80 & 92.31 & 88.43 & 84.45 & 82.12 & 74.32 & 72.75 & 72.76 & 77.24 \\
\rowcolor{oursblue} \textbf{VS-CPT} & \textbf{52.81} & \textbf{93.24} & \textbf{91.21} & \textbf{85.87} & \textbf{84.32} & \textbf{77.04} & \textbf{72.98} & \textbf{76.12} & \textbf{79.20} \\
\bottomrule
\end{tabular}
\caption{Reinforcement learning results initialized from different CPT checkpoints on Qwen3.5-9B-Base and Qwen3.5-35B-A3B-Base (pass@1 accuracy in \%).}
\label{tab:rl_results}
\end{table}

\subsection{Main Results}
\label{sec:main_results}

Table~\ref{tab:main_results} reports results across eight benchmarks. On Qwen3.5-9B-Base and Qwen3.5-35B-A3B-Base, Full-Chain CPT trails Freeze ViT by 1.08 and 0.89 percentage points in mean accuracy, respectively. VS-CPT assigns nonzero visual weights to 12.81\% and 11.03\% of answer tokens and achieves mean accuracies of 74.24\% and 76.57\%, respectively. On 9B, these results exceed Freeze ViT by 1.61 percentage points and Full-Chain CPT by 2.69 percentage points. On 35B-A3B, the corresponding gains are 0.88 and 1.77 percentage points. Coarse-Only trails VS-CPT by 0.91 percentage points on 9B and 1.21 on 35B-A3B, while Fine-Only trails it by 0.79 and 0.52 percentage points, respectively. These results suggest that the two stages complement each other. Either stage alone may retain non-visual tokens, as illustrated in Figure~\ref{fig:visualization}.

Table~\ref{tab:rl_results} shows that the advantage in mean accuracy persists after reinforcement learning. With VS-CPT initialization, Qwen3.5-9B-Base and Qwen3.5-35B-A3B-Base achieve mean accuracies of 76.47\% and 79.20\%, respectively. The gains are 2.16 and 1.75 percentage points over Freeze ViT initialization and 2.48 and 1.96 percentage points over Full-Chain CPT initialization, respectively.

\subsection{General Visual Representation on ImageNet}
\label{sec:imagenet_results}

\begin{wraptable}{r}{0.49\textwidth}
\vspace{-\intextsep}
\vspace{-\abovecaptionskip}
\centering
\footnotesize
\caption{ImageNet-1K Top-1 classification accuracy (\%) of frozen ViT features after multimodal CPT, evaluated with kNN and linear probing on the full ImageNet-1K training set.}
\label{tab:imagenet_results}
\setlength{\tabcolsep}{4pt}
\resizebox{\linewidth}{!}{%
\begin{tabular}{lcc}
\toprule
\textbf{ViT Checkpoint} & \textbf{kNN ($k=10$)} & \textbf{Linear Probe} \\
\midrule
\multicolumn{3}{l}{\textit{Qwen3.5-9B-Base}} \\
\midrule
Base & 65.13 & 64.91 \\
Full-Chain CPT & 64.84 & 64.68 \\
\rowcolor{oursblue} \textbf{VS-CPT} & \textbf{66.02} & \textbf{66.14} \\
\midrule
\multicolumn{3}{l}{\textit{Qwen3.5-35B-A3B-Base}} \\
\midrule
Base & 61.49 & 64.01 \\
Full-Chain CPT & 60.84 & 63.89 \\
\rowcolor{oursblue} \textbf{VS-CPT} & \textbf{61.98} & \textbf{64.53} \\
\bottomrule
\end{tabular}%
}
\end{wraptable}
To directly evaluate how Long CoT mid-training affects general visual representations, we extract frozen ViT features from each CPT checkpoint and measure Top-1 classification accuracy on ImageNet-1K \citep{deng2009imagenet} using kNN with $k=10$ and ridge linear probing on the full training set. On Qwen3.5-9B-Base (Table~\ref{tab:imagenet_results}), kNN accuracy falls from 65.13\% before CPT to 64.84\% after Full-Chain CPT, and linear probe accuracy falls from 64.91\% to 64.68\%. VS-CPT achieves 66.02\% kNN accuracy and 66.14\% linear probe accuracy, gains of 0.89 and 1.23 percentage points over Base and 1.18 and 1.46 percentage points over Full-Chain CPT, respectively. On Qwen3.5-35B-A3B-Base, Full-Chain CPT lowers kNN accuracy from 61.49\% to 60.84\% and linear probe accuracy from 64.01\% to 63.89\%. VS-CPT reaches 61.98\% and 64.53\%, respectively, exceeding Base by 0.49 and 0.52 percentage points and Full-Chain CPT by 1.14 and 0.64 percentage points. These results are consistent with the hypothesis that selective visual updates help preserve visual representations during Long CoT training.

\begin{table}[tbp]
\centering
\footnotesize
\setlength{\tabcolsep}{3pt}
\begin{tabular}{lccccccccc}
\toprule
\multirow{2}{*}{\textbf{Training Mixture}} & \multicolumn{4}{c}{\textbf{Multimodal Perception}} & \multicolumn{4}{c}{\textbf{Multimodal Reasoning}} & \multirow{2}{*}{\textbf{Overall}} \\
\cmidrule(lr){2-5} \cmidrule(lr){6-9}
& CountQA & OCRB & VStar & RWQA & MathV & MMMU-P & OCR-R & ChartM & \\
\midrule
Full-Chain CPT (0\% Caption) & 45.09 & 89.12 & 83.75 & 75.90 & 76.13 & 64.19 & 68.80 & 69.41 & 71.55 \\
Full-Chain CPT (Caption/CoT 1:2) & 47.00 & 90.87 & 87.17 & 77.59 & 72.86 & 63.12 & 67.28 & 66.98 & 71.61 \\
Full-Chain CPT (Caption/CoT 1:1) & 47.19 & 91.14 & \textbf{87.60} & 77.18 & 70.77 & 62.82 & 65.62 & 62.48 & 70.60 \\
\rowcolor{oursblue} \textbf{VS-CPT (0\% Caption)} & \textbf{49.23} & \textbf{91.57} & 87.48 & \textbf{78.92} & \textbf{77.71} & \textbf{66.02} & \textbf{70.06} & \textbf{72.95} & \textbf{74.24} \\
\bottomrule
\end{tabular}
\caption{Comparison between VS-CPT and mixing image caption data into Full-Chain CPT under a fixed training budget on Qwen3.5-9B-Base (pass@1 accuracy in \%).}
\label{tab:caption_mixing}
\end{table}

\subsection{Comparison with Caption Data Mixing}
\label{sec:caption_mixing}

We test whether adding image captions to Full-Chain CPT improves perception under a fixed token budget. Table~\ref{tab:caption_mixing} compares caption-to-CoT ratios of 1:2 and 1:1. At 1:1, VStarBench accuracy rises from 83.75\% to 87.60\%, while ChartMuseum accuracy falls from 69.41\% to 62.48\%. Without captions, VS-CPT achieves 74.24\% mean accuracy, 3.64 percentage points above the 1:1 mixture (70.60\%).

\begin{figure}[tbp]
\centering
\includegraphics[width=\textwidth]{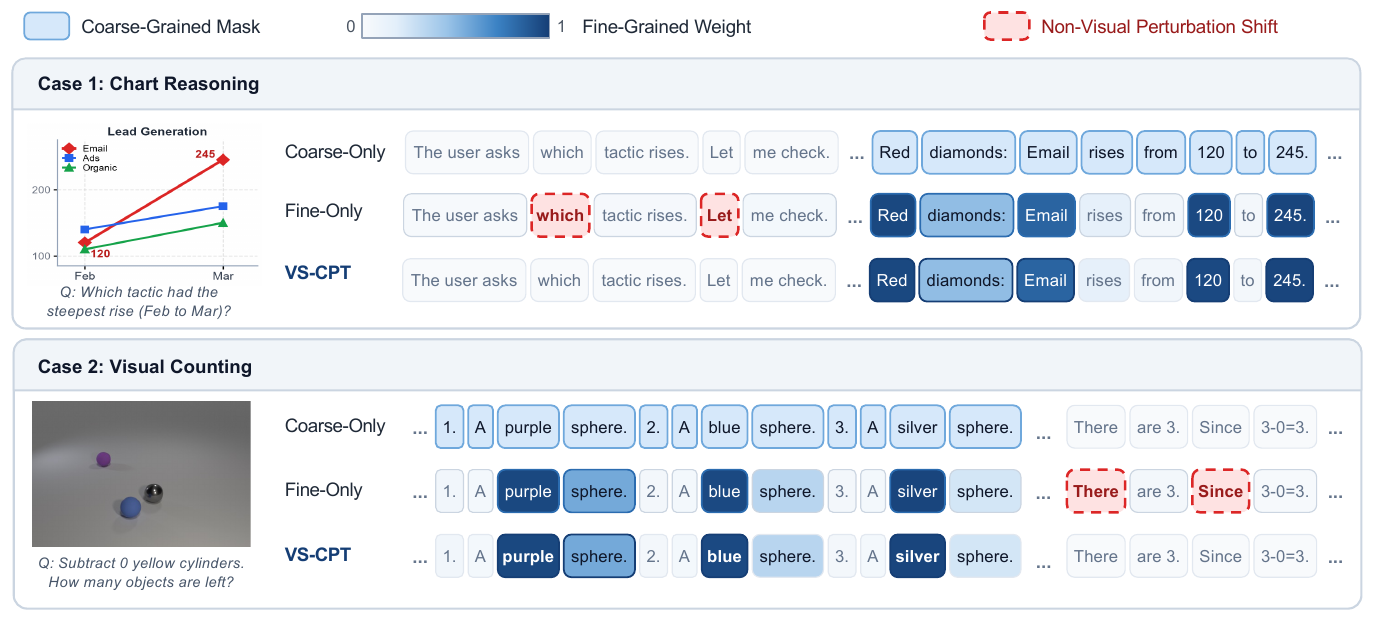}
\caption{Qualitative visualization of token-level visual supervision in VS-CPT on chart-reasoning and visual-counting trajectories. Darker blue shading indicates higher visual weight, and red dashed boxes mark non-visual perturbation shifts. In these examples, Coarse-Only assigns weight to syntactic fillers within visual-reading spans, while Fine-Only assigns weight to some discourse tokens. VS-CPT reduces the weights of both types of tokens.}
\label{fig:visualization}
\end{figure}

\subsection{Visualization}
\label{sec:visualization}

Figure~\ref{fig:visualization} illustrates token-level visual supervision on chart-reasoning and visual-counting trajectories under Coarse-Only, Fine-Only, and full VS-CPT. In these examples, Coarse-Only assigns uniform weights to syntactic fillers within visual-reading spans, including prepositions, item indices, and articles. Fine-Only down-weights these fillers but assigns nonzero weights to discourse tokens such as ``which'', ``Let'', ``There'', and ``Since''. Combining both stages in VS-CPT suppresses the influence of these non-visual distribution shifts on visual updates while retaining high weights for chart values and object colors.

\section{Conclusion}
\label{sec:conclusion}

We studied how the choice of token-level supervision for the visual branch affects multimodal Long CoT CPT. VS-CPT combines offline semantic tagging with online JS divergence weighting to update the ViT and Aligner selectively while retaining full-chain supervision for the LLM. On Qwen3.5-9B-Base and Qwen3.5-35B-A3B-Base, roughly 11\% to 13\% of answer tokens receive nonzero visual weights. On both models, VS-CPT achieves higher mean accuracy on the perception and reasoning benchmarks than either Freeze ViT or Full-Chain CPT. The ImageNet-1K results also suggest that selective updates can help preserve visual representations during CPT.

\section*{Limitations}

Our study has several limitations. First, computing online JS divergence requires an additional teacher-forced forward pass under image perturbation. On Qwen3.5-9B-Base, this training procedure increases step time by 19.8\% relative to Full-Chain CPT (Appendix~\ref{app:efficiency}). Second, the offline VS-Jev-2B tagger is trained on consensus annotations distilled from stronger teacher models, so its boundary accuracy may depend on domain coverage when extended to substantially different visual modalities. Third, our current experiments focus on static single-image and multi-image reasoning benchmarks, leaving extensions to video understanding and interactive multi-turn visual environments for future work.

\section*{Contributors}
Jiancong Xie$^*$, Shijun Wan$^*$, Jiaohao Xu\emailicon, Yahui Liu\emailicon, Fan Gao, Hui Zhang, Dongyang Ma, Jiaqi Feng, Hongxiang Jiang, Qixiong Wang, Xi Xiang, Maofei Que, Yuedong Yang, Mu Chuan

{\small
  \setlength{\bibsep}{3pt plus 1pt}
  \bibliography{custom}
}

\appendix

\section{Training Corpus Construction}
\label{app:training_data}

We collect and curate our multimodal Long CoT continual pre-training corpus $\mathcal{D}$ from 186 source datasets spanning nine visual domains, namely chart and table understanding, OCR and document understanding, mathematics, general VQA, science and medical reasoning, knowledge, grounding and detection, counting, and spatial and 3D reasoning. After excluding a held-out validation split, the corpus contains 5,246,109 image-grounded training trajectories, totaling approximately 18.25 billion multimodal tokens across images and text and an estimated 12.47 billion answer tokens excluding prompts and visual tokens. Table~\ref{tab:corpus_composition} summarizes the sample counts and estimated answer token proportions across all nine domains.

For the reinforcement learning experiments, we use an in-house multimodal RL dataset comprising 8,886 verifiable prompts across four domains, including 3,631 STEM, 3,604 general visual understanding, 1,060 spatial reasoning, and 591 chart reasoning samples. In total, the RL corpus references 17,229 images, with 2,984 multi-image prompts accounting for 33.58\% of the dataset. All CPT checkpoints are trained on the identical RL prompt pool and reward setup to isolate the effect of mid-training initialization.

\begin{table*}[ht]
\centering
\footnotesize
\setlength{\tabcolsep}{5pt}
\resizebox{\textwidth}{!}{\begin{tabular}{llcccc}
\toprule
\textbf{Domain Category} & \textbf{Representative Sources} & \textbf{Samples} & \textbf{Sample \%} & \textbf{Ans.\ Tok.} & \textbf{Tok.\ \%} \\
\midrule
Chart \& Table & SBSFigures~\cite{shinoda2024sbs}, SPIQA~\cite{pramanick2024spiqa}, ChartGemma~\cite{masry2025chartgemma}, UniChart~\cite{masry2023unichart} & 2,044,011 & 38.96 & 4.12B & 33.05 \\
OCR \& Document & MapQA~\cite{li2025mapqa}, ArxivQA~\cite{li2024multimodal}, TextVQA~\cite{gao2021structured}, SynthDoG~\cite{kim2022ocr}, olmOCR-mix~\cite{poznanski2025olmocr}, SROIE~\cite{huang2019icdar2019} & 1,161,836 & 22.15 & 2.11B & 16.89 \\
Mathematics & CLEVR-Math~\cite{lindstrom2022clevr}, Geo170K~\cite{gao2025g}, RAVEN~\cite{zhang2019raven} & 699,096 & 13.33 & 2.11B & 16.94 \\
General VQA & COCO-VQA~\cite{kafle2017visual}, LLaVA-150K~\cite{wang2024vigc}, ALLaVA~\cite{chen2024allava}, NLVR2~\cite{suhr2019corpus}, LVIS-Instruct4V~\cite{wang2023see} & 696,924 & 13.28 & 2.13B & 17.05 \\
Science \& Medical & PMC-VQA~\cite{zhang2023pmc}, PathVQA~\cite{he2020pathvqa} & 344,145 & 6.56 & 1.20B & 9.61 \\
Knowledge & DenseFusion-1M~\cite{li2024densefusion}, ShareGPT4o~\cite{chen2025sharegpt}, ShareGPT4V~\cite{chen2024sharegpt4v}, TextCaps~\cite{sidorov2020textcaps} & 210,951 & 4.02 & 0.25B & 2.02 \\
Grounding \& Detection & DOTA~\cite{xia2018dota}, BDD100k-sub~\cite{yu2020bdd100k}, Francesco Detection & 46,477 & 0.89 & 0.53B & 4.23 \\
Counting & TallyQA~\cite{acharya2019tallyqa} & 28,416 & 0.54 & 0.02B & 0.14 \\
Spatial \& 3D Reasoning & SpaceLLaVA~\cite{foutter2024space}, RoboPoint~\cite{yuan2024robopoint} & 14,253 & 0.27 & 0.01B & 0.08 \\
\midrule
\textbf{Total} & \textbf{Multimodal Long CoT Corpus $\mathcal{D}$} & \textbf{5,246,109} & \textbf{100.00} & \textbf{12.47B} & \textbf{100.00} \\
\bottomrule
\end{tabular}}
\caption{Composition of our multimodal Long CoT continual pre-training corpus $\mathcal{D}$ across nine visual domains from 186 source datasets. Sample counts are exact over the image-grounded training split; answer token counts (Ans.\ Tok.) are estimated via stratified sampling and exclude prompt and image tokens.}
\label{tab:corpus_composition}
\end{table*}

\section{Details and Analysis of VS-Jev-2B}
\label{app:jev_analysis}

\paragraph{Consensus Annotation Protocol.}
To build the reference annotation set $\mathcal{D}_{\mathrm{ann}}$, we sample trajectories stratified across source domains, task categories, and response lengths. Each trajectory is segmented into contiguous, character-aligned textual units, and three thinking-enabled teacher models, namely Qwen3.8-flash-next, Kimi K3, and GPT-6-Sol, independently label every unit conditioned on the identical image, question, and complete trajectory. Final unit labels are determined via majority voting with conflict resolution, followed by automated verification of unit coverage, label validity, and exact character alignment. Under our annotation guidelines, a unit receives the \texttt{visual\_reading} tag when it directly extracts or describes concrete visual evidence from the image, including objects, text, numerical values, colors, positions, and spatial relationships during either initial inspection or visual backtracking. Units that perform arithmetic on previously extracted values, apply formulas, restate the prompt, or structure discourse are excluded from \texttt{visual\_reading} even if they contain numbers or visual terms. When projecting unit tags to CPT student models, we map character spans independently through each student's tokenizer so that token-level masks $m_t$ align accurately across both Qwen3.5-9B-Base and Qwen3.5-35B-A3B-Base. We also manually inspected randomly sampled trajectories to check whether the consensus labels distinguished visual reading from non-visual reasoning. Table~\ref{tab:jev_hyperparams} summarizes the annotation and training configuration of VS-Jev-2B.

\begin{table}[t]
\centering
\footnotesize
\setlength{\tabcolsep}{4pt}
\begin{tabular}{ll}
\toprule
\textbf{Component} & \textbf{Configuration} \\
\midrule
Initialization & UniJev/CORA-2B (Qwen3.5-2B) \\
Teacher Models & Qwen3.8-flash-next, Kimi K3, GPT-6-Sol \\
Dataset Split & 3,775 train / 366 val (group-disjoint) \\
Trainable Modules & Decision head, LLM LoRA, visual merger \\
Loss Function & Label-smoothed BCE ($\epsilon = 0.1$) \\
Inference Threshold & $\tau_{\mathrm{Jev}} = 0.5$ \\
\bottomrule
\end{tabular}
\caption{Annotation and training configuration of the offline coarse-grained tagger VS-Jev-2B.}
\label{tab:jev_hyperparams}
\end{table}

\paragraph{Coarse vs.\ Fine-Grained Tagging.}
A natural question is whether VS-Jev-2B can directly predict fine-grained perturbation labels offline, eliminating the need for online dual-forward weighting. To test this, we keep the same training split and model architecture while replacing the coarse semantic \texttt{visual\_reading} targets with fine-grained token labels derived from a strong teacher model's prediction shifts between original and corrupted images. As shown in Table~\ref{tab:jev_ablation}, coarse semantic tagging reaches 95.34\% accuracy and 89.19\% F1, whereas direct fine-grained supervision drops to 90.72\% accuracy and 69.67\% F1. These scores measure agreement with different targets. The higher F1 for coarse semantic tagging motivates our choice to use VS-Jev-2B for offline span detection and the current student for online sensitivity estimates.

\begin{table}[t]
\centering
\footnotesize
\setlength{\tabcolsep}{4pt}
\begin{tabular}{lcc}
\toprule
\textbf{VS-Jev-2B Target} & \textbf{Accuracy} & \textbf{F1} \\
\midrule
Fine-Grained Perturbation Labels & 90.72\% & 69.67\% \\
\rowcolor{oursblue} \textbf{Coarse Semantic Tags (Ours)} & \textbf{95.34\%} & \textbf{89.19\%} \\
\bottomrule
\end{tabular}
\caption{Validation performance of VS-Jev-2B trained on coarse semantic visual-reading tags versus fine-grained perturbation labels on the 366-sample validation split.}
\label{tab:jev_ablation}
\end{table}

\section{ViT Evaluation Setup on ImageNet-1K}
\label{app:vit_eval}

To assess how multimodal Long CoT CPT affects general visual representations in Section~\ref{sec:imagenet_results}, we isolate the frozen vision encoder from each checkpoint and extract pre-merger final-layer features on ImageNet-1K \citep{deng2009imagenet} without updating ViT parameters. Evaluating features prior to the visual merger isolates vision-encoder representation quality from the downstream projector. Patch-level outputs are aggregated into a global image representation via average pooling.

\paragraph{kNN Classification.}
We extract frozen global embeddings over the full 1.28 million ImageNet-1K training split as the reference bank. For each of the 50,000 validation images, we retrieve the $k=10$ nearest training embeddings by cosine similarity and compute Top-1 classification accuracy via similarity-weighted voting.

\paragraph{Full-Set Ridge Linear Probing.}
We fit an L2-regularized ridge regression classifier directly on the frozen embeddings extracted from the full 1.28 million ImageNet-1K training split and report Top-1 classification accuracy on the standard 50,000-image validation split.

\section{Computational Overhead and Efficiency}
\label{app:efficiency}

\paragraph{Offline Tagging Cost.}
Offline corpus annotation with frozen VS-Jev-2B scans the entire training corpus of 5.25 million trajectories in 16 hours using 32 H800 GPUs. This is a one-time preprocessing cost whose token-level masks are reused across Qwen3.5-9B-Base, Qwen3.5-35B-A3B-Base, and all ablation runs.

\paragraph{Online CPT Throughput.}
We benchmark online wall-clock step time on 16 NVIDIA B300 GPUs using Qwen3.5-9B-Base with a global batch size of 256, micro batch size of 1, maximum sequence length of 65,536, BF16 precision, and tensor, pipeline, and context parallelism all set to 1. As reported in Table~\ref{tab:efficiency}, VS-CPT averages 107.2 seconds per step, compared with 86.51 seconds for Freeze ViT and 89.48 seconds for Full-Chain CPT, corresponding to a 23.91\% increase over Freeze ViT and 19.8\% over Full-Chain CPT. We run the corrupted-image pass under \texttt{no\_grad}, so this pass requires no backward computation.

\begin{table}[ht]
\centering
\small
\setlength{\tabcolsep}{4.5pt}
\begin{tabular}{lcc}
\toprule
\textbf{Method} & \textbf{Time (s/step)} & \textbf{Rel.\ Time}  \\
\midrule
Freeze ViT & 86.51 & 1.00$\times$ \\
Full-Chain CPT & 89.48 & 1.03$\times$\\
\rowcolor{oursblue} \textbf{VS-CPT} & \textbf{107.2} & \textbf{1.24$\times$}  \\
\bottomrule
\end{tabular}
\caption{Per-step wall-clock time comparison on 16 NVIDIA B300 GPUs for Qwen3.5-9B-Base with global batch size 256, maximum sequence length 65,536, and BF16 precision.}
\label{tab:efficiency}
\end{table}

\section{Soft Weighting vs.\ Hard Binary Mask}
\label{app:binary_mask}

VS-CPT converts online JS divergence $d_t$ into continuous visual weights via dead-zone suppression and concave saturation, $s_t = \tanh(\max(d_t - \tau_0, 0) / T)$. To examine the benefit of smooth continuous weighting over discrete selection, we conduct an ablation on Qwen3.5-9B-Base. Table~\ref{tab:binary_vs_soft} compares VS-CPT against a hard binary variant that replaces $s_t$ with a 0/1 indicator $w_t = m_t \cdot \mathbf{1}[d_t > \tau]$. The binary mask yields a lower mean perception score than soft weighting, with a smaller difference in mean reasoning scores. This pattern suggests that down-weighting weak perturbations may be particularly useful for perception tasks.

\begin{table}[ht]
\centering
\footnotesize
\setlength{\tabcolsep}{3.5pt}
\begin{tabular}{@{}lcccc@{}}
\toprule
\textbf{Method} & \textbf{ViT Tok.} & \textbf{Perception} & \textbf{Reasoning} & \textbf{Overall} \\
\midrule
Binary Mask & 12.81\% & 75.23 & 71.50 & 73.47 \\
\rowcolor{oursblue} VS-CPT & 12.81\% & 76.80 & 71.69 & 74.24 \\
\bottomrule
\end{tabular}
\caption{Comparison between hard 0/1 thresholding and smooth concave weighting in VS-CPT on Qwen3.5-9B-Base, reporting active visual token ratio, multimodal perception average, multimodal reasoning average, and eight-benchmark overall accuracy in \%.}
\label{tab:binary_vs_soft}
\end{table}